%% file: main.tex
\documentclass[11pt]{article}
\usepackage{acl}
\usepackage{times}
\usepackage{latexsym}
\usepackage[T1]{fontenc}
\usepackage[utf8]{inputenc}
\usepackage{microtype}
\usepackage{graphicx}
\usepackage{subcaption}
\usepackage{placeins}%
\usepackage{booktabs}
\usepackage{array}%
\usepackage{multirow}
\usepackage{xcolor}
\usepackage{alltt}%
\usepackage{amsmath}
\usepackage{amssymb}
\usepackage{mathtools}
\usepackage{amsthm}
\usepackage{algorithm}
\usepackage{algorithmic}
\usepackage[capitalize,noabbrev]{cleveref}%
\theoremstyle{plain}

\theoremstyle{definition}

\theoremstyle{remark}

\input{sections/macros}

\title{SelfSCRIBE: Self-Distillation Policy Optimization from Verified Teacher Rollouts}

\author{Nadav Benedek \\
  Two Delta \\\And
  Tal Fialkow \\
  Two Delta \\\And
  Eli David \\
  Two Delta \\}

\begin{document}
\maketitle

\input{sections/abstract}
\input{sections/introduction}
\input{sections/style_drift}
\input{sections/background}
\input{sections/method}

\input{sections/experiments}

\input{sections/conclusion}

\input{sections/limitations}

\bibliography{refs}

\clearpage%
\appendix
\input{sections/appendix}
\end{document}

%% file: sections/macros.tex
\newcommand{\sdpo}{SDPO}
\newcommand{\method}{SelfSCRIBE}%

\newcommand{\pis}{\pi_{s}}%
\newcommand{\pit}{\pi_{t}}%
\newcommand{\E}{\mathbb{E}}
\newcommand{\KL}{\mathrm{KL}}
\newcommand{\lcb}{LCBv6}
\newcommand{\ifeval}{IFEval}
\newcommand{\mmlupro}{MMLU-Pro}

%% file: sections/abstract.tex
\begin{abstract}
Self-Distillation Policy Optimization (\sdpo) turns the textual feedback on a model's own attempt into a dense training signal: the same model, conditioned on the feedback, acts as a teacher whose next-token predictions are distilled into the unconditioned student.
We discover a limitation: the privileged context induces an unwanted answer style in the teacher, the student copies that style and carries it to unrelated tasks, and this bad-style drift contributes to the forgetting under \sdpo.
Moreover, we find that letting the teacher write the response gives better guidance and makes the teacher's samples verifiable, a check that \sdpo\ cannot make since its teacher never writes.
We propose \method, in which the teacher writes, each teacher sample is verified, and the student is distilled along the teacher's tokens.
A hardness-adaptive rollout allocation that favours the unsolved questions curbs the drift, and the result is better learning with less forgetting.
On LiveCodeBench v6, \method\ \textbf{reaches 55.0 against 51.5} for \sdpo\ with Qwen3-8B and \textbf{41.5 against 35.4} with Qwen3-1.7B, while \sdpo\ \textbf{loses 10 \ifeval\ points} at 8B and \method\ loses almost none.
We release the code of the presented method.
\end{abstract}

%% file: sections/introduction.tex
\section{Introduction}
\label{sec:intro}

Reinforcement learning with verifiable rewards (RLVR, \citealp{guo2025deepseekr1}) trains a language model from a scalar: the program passed the tests or it did not.
However, in \textit{rich-feedback} scenarios the scalar reward discards most of what the environment knows: a compiler error names the offending line, and a failing test names the input.

\sdpo\ \citep{hubotter2026sdpo} names this setting reinforcement learning with rich feedback (RLRF) and keeps the information.
\sdpo\ conditions a copy of the current model on the privileged feedback, calls the conditioned copy the teacher, and distills the teacher's next-token distribution into the unconditioned student along the student's own response.
The gradient lands on every token the student produced.
On LiveCodeBench v6 (\lcb, \citealp{jain2024livecodebench}) \sdpo\ gains much over Group Relative Policy Optimization (GRPO, \citealp{shao2024deepseekmath}) at a fraction of the generations.

\begin{figure}[!t]
\centering
\includegraphics[width=0.80\columnwidth]{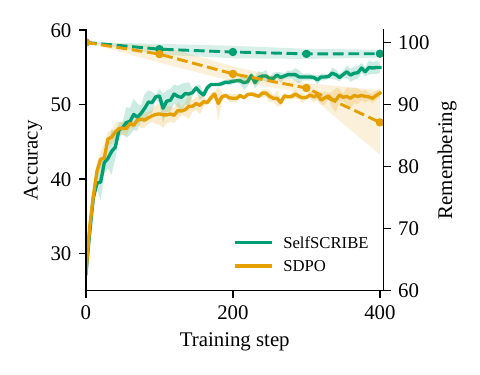}
\caption{\method\ \textbf{learns more and forgets less} than \sdpo\ on Qwen3-8B.
Solid, left axis: \lcb\ accuracy during training.
Dashed, right axis: remembering, the product of the held-out \ifeval\ and \mmlupro\ accuracies relative to the base model (step 0 is 100 percent).
Shaded regions show the standard deviation across three seeds.
}
\label{fig:front}
\vspace{0pt}
\includegraphics[width=0.78\columnwidth]{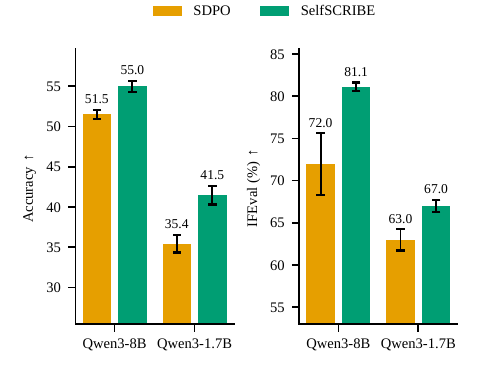}
\caption{\method\ \textbf{wins at both model sizes}. \method\ against \sdpo\ at step 400: \lcb\ accuracy (left) and held-out \ifeval\ (right), Qwen3-8B and Qwen3-1.7B, mean $\pm$ standard deviation over three seeds.
}
\label{fig:headline}
\end{figure}

\begin{figure*}[t]
\centering
\captionsetup[subfigure]{margin={0.24\linewidth,0pt}}%
\begin{subfigure}[t]{0.24\textwidth}\centering\includegraphics[width=\linewidth]{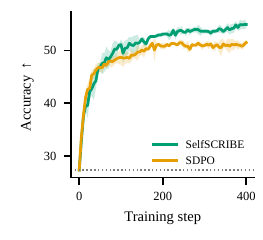}\caption{Accuracy, 8B}\label{fig:curves}\end{subfigure}\hfill
\begin{subfigure}[t]{0.24\textwidth}\centering\includegraphics[width=\linewidth]{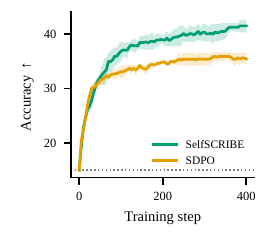}\caption{Accuracy, 1.7B}\label{fig:curves-1p7b}\end{subfigure}\hfill
\begin{subfigure}[t]{0.24\textwidth}\centering\includegraphics[width=\linewidth]{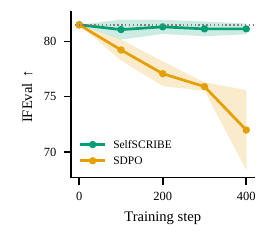}\caption{Remembering, 8B}\label{fig:forgetting}\end{subfigure}\hfill
\begin{subfigure}[t]{0.24\textwidth}\centering\includegraphics[width=\linewidth]{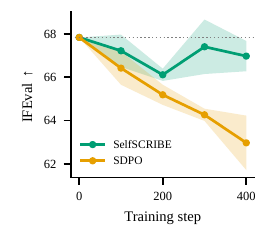}\caption{Remembering, 1.7B}\label{fig:forgetting-1p7b}\end{subfigure}
\caption{
    \method\ \textbf{keeps improving, and forgets less}.
\lcb\ accuracy during training (a, b) and held-out \ifeval\ at the milestones (c, d), Qwen3 at 8B and 1.7B, mean over three seeds with the standard deviation shaded. The dotted line is the base model.
}
\label{fig:main-curves}
\end{figure*}

\sdpo\ makes one design choice that we revisit here: the student always writes the response that carries the loss.
The teacher sees the feedback and knows a correct solution, but \sdpo\ asks the teacher only to \textbf{re-score what the student already wrote}.
The loss corrects the student where the student went and never shows the student where to go.
\sdpo\ leaves a capability unused, and it has no way to check the teacher: since the teacher never writes,\textbf{ \sdpo\ cannot tell whether the teacher would be right or wrong}, so the guidance it distills is never verified.

We propose to \textbf{let the teacher write}.
The student still samples a group of responses per question, and these responses still produce the feedback and the success indicators.
Then the privileged-feedback-conditioned teacher samples a response, the verifier tests each teacher sample, and the loss distills the student toward the teacher \textbf{along the teacher's tokens}.
When a teacher sample fails and a teacher \textbf{sibling} of the same question passes, we replace the failed sample by a uniformly drawn passing sibling.
The student therefore learns to produce, without the feedback, what the model produces with the privileged feedback.
We present \method: \textbf{Self}-distillation with \textbf{S}uccess \textbf{C}ache, \textbf{R}ollout-\textbf{I}nformed, \textbf{B}udgeted teacher \textbf{E}xamples, where the teacher is a copy of the model itself and acts as the scribe who writes the answer that the student learns from.

We also observed a second \textbf{limitation} of \sdpo: the teacher's unwanted privileged-context answer style, in which the teacher first evaluates a supposedly correct answer given in its context, spreads into the student's answers and reaches unrelated tasks, and this bad-style drift is behind much of the forgetting (\cref{sec:styledrift}).
The bad style \textbf{makes the student hallucinate}: the student answers with a reflection on a correct answer it supposedly saw in its context, even when its prompt holds none (excerpts in \cref{app:teacher-style}).

Four observations on the \sdpo\ training runs motivated four additional components, one of which curbs the drift.

First, the model often solves a question once, by a student or a verified teacher sample, then fails the question for hundreds of steps, and the passing solution disappears as soon as the next group fails.
A \textit{success memory} keeps every verified solution of every question for the whole run and places one of them into the teacher context whenever the current group has none.

Second, we observe that the pass rate of the training questions is bimodal: after a few epochs the model solves about half of the questions every time and never solves a large minority.
A \textit{hardness-adaptive allocation} gives the unsolved questions several times more rollouts than the solved ones and weights each rollout's loss by the same hardness factor, inspired by Reinforce-Ada \citep{xiong2025reinforceada}.

Third, the exponential-moving-average teacher lags the student by about a hundred steps at the rate used by \sdpo.
A periodic reset of the teacher to the student removes the lag.

Fourth, we found that the optimizer decides how much the student forgets: training the hidden-layer matrices with GefenMuon \citep{jordan2024muon,benedek2026gefen,liu2025muon}, a memory-light optimizer with orthogonalised momentum, keeps 3.3 to 4.2 more \ifeval\ points than AdamW at both model sizes, possibly because the orthogonalised update spreads each step over all directions of a weight matrix instead of the few that dominate the gradient.

Our contributions are as follows.
(1) Teacher rollouts with success replacement (\S\ref{sec:tr}), a change in who writes the response in self-distillation, with a verifier in the loop.
(2) A hardness-adaptive rollout allocation (\S\ref{sec:ada}), a success memory (\S\ref{sec:sc}) and a teacher reset (\S\ref{sec:er}) that each address a measured failure mode of the training dynamics.
(3) A study on \lcb\ with Qwen3-8B and Qwen3-1.7B \citep{yang2025qwen3} (\S\ref{sec:experiments}), with seeds, held-out forgetting on \ifeval\ \citep{zhou2023ifeval} and \mmlupro\ \citep{wang2024mmlupro}, and one-at-a-time ablations (\S\ref{sec:ablations}), that \textbf{improves} over \sdpo\ by \textbf{3 to 6 points} of accuracy at both sizes over three seeds with equal or lower forgetting (\cref{fig:front,fig:headline,fig:main-curves}).
(4) A finding on \textbf{style drift} (\S\ref{sec:styledrift}): the teacher's privileged-context style spreads into the student's answers, and the spread into held-out tasks is the forgetting that the \ifeval\ score measures.
(5) A finding on the \textbf{effect of the optimizer on the forgetting} (\S\ref{sec:ablations}): with the same components, GefenMuon forgets less than AdamW, 3.3 to 4.2 \ifeval\ points at both model sizes, with equal or better accuracy.
Related work is discussed in Appendix~\ref{sec:related}.

%% file: sections/style_drift.tex
\section{A Limitation of \sdpo: Privileged-Context Style Drift}
\label{sec:styledrift}
\begin{figure*}[t]
\centering
\begin{subfigure}[t]{0.32\textwidth}\centering\includegraphics[width=\linewidth]{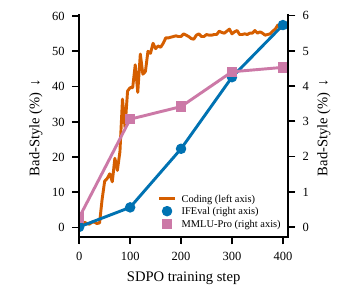}\caption{Bad-style drift}\label{fig:sdpodrift-a}\label{fig:sdpodrift-b}\end{subfigure}\hfill
\begin{subfigure}[t]{0.32\textwidth}\centering\includegraphics[width=\linewidth]{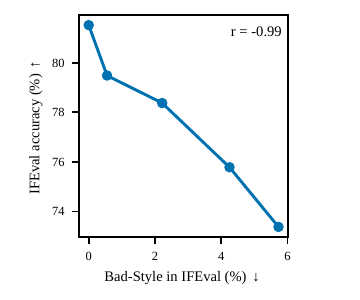}\caption{\ifeval}\label{fig:sdpodrift-c}\end{subfigure}\hfill
\begin{subfigure}[t]{0.32\textwidth}\centering\includegraphics[width=\linewidth]{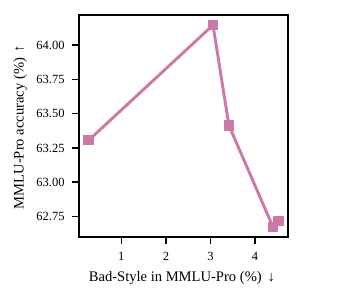}\caption{\mmlupro}\label{fig:sdpodrift-d}\end{subfigure}
\caption{\textbf{The \sdpo\ teacher's style spreads from code to unrelated tasks and exacerbates the loss of instruction following}. \sdpo\ on Qwen3-8B.
(a) As training on code continues, more bad-style answers appear in the held-out coding answers (left axis): the \sdpo\ student mimics the teacher's style when answering the 131 validation questions.
More bad-style answers also appear on the unrelated IFEval and MMLU-Pro tasks (right axis, its own scale).
(b) IFEval accuracy \textbf{falls} as the bad style reaches the IFEval answers.
IFEval scores the form of the answer itself (commas, letter case, word counts), which is exactly what the style breaks.
(c) In MMLU-Pro the answers also pick up the bad style, but accuracy does not move: MMLU-Pro is multiple choice, and the style changes how the answer is written, not which option is chosen.}
\label{fig:sdpodrift}
\end{figure*}

We notice that the \sdpo\ teacher answers under a privileged prompt and writes in a style of its own, and \textit{the student copies that style}.
On the training task this style-copying is invisible, because the style does not change the coding score.
However, on unrelated benchmarks such as \ifeval\ the copied style breaks the constraints of the answer, and this is what appears as forgetting.

\paragraph{The teacher answers in a different style than the student.}
The privileged prompt of \sdpo\ wraps a correct answer, when the student finds one among its own responses to the question, in a fixed template: the question, the line ``Correct solution:'', that answer's code, and the instruction ``Correctly solve the original question.''
The prompt hands the teacher a correct program and asks the teacher to solve the question.
A \textbf{capable} model does what a person would do in that situation: the model first \textbf{reviews} the program instead of immediately writing the answer.
The Qwen3-8B teacher opens with a sentence such as ``The provided solution is indeed **correct, efficient, and well-structured**'' (the asterisks are markdown bold, written out by the model), adds a checkmark emoji, and then restates or lightly edits the code.

Four surface marks characterise these answers: a \emph{review-opener} (the first sentence talks about ``the provided solution''), praise, markdown bold in the first line, and a checkmark emoji (exact definitions in Appendix~\ref{app:teacher-style}).

We call an answer \emph{teacher-style} when it shows at least two of these marks, one of them the review-opener or the praise, and we use this one definition for every number in this paper.

Under the privileged prompt the teacher writes such answers almost always when a correct solution is in the prompt and almost never when the prompt holds only failure feedback (98\% against 4\%, Appendix~\ref{app:teacher-style}).

The base model almost never writes such answers.
The \sdpo\ \textit{template induces the style}, not the question.

The student never sees the correct solution.
\sdpo\ trains the student to match the teacher's next-token distribution under the plain prompt, token by token, along the student's own responses, which the teacher scores with the solution in view.
Whatever the teacher does systematically under the privileged prompt therefore becomes a target for the student under the plain prompt.
A review of a solution that is present in the teacher's context becomes, in the student,\textbf{ a review of a solution that is not there} (a hallucination).
\textbf{The student mimics the bad teacher style on questions it answers alone.}
We call this unwanted transfer \emph{Privileged-Context Style Drift}: answer style that the privileged context induces in the teacher is distilled into the student as its default style.
\Cref{fig:sdpodrift-a} measures the drift (protocol in Appendix~\ref{app:teacher-style}).
The base model almost never writes such hallucinated answers.
Within the first 150 steps of \sdpo\ training they become the majority of the student's answers, and they stay the majority to the end.
At step 400 the student answers a validation question, with nothing but the question in its prompt, by writing ``The provided solution is **correct, efficient, and well-structured**'' followed by a program.

The drifted student's passing responses are the correct answers shown to the teacher in the next steps.
Once the drift has started, the ``correct solution'' shown to the teacher opens with a review of a solution, so the teacher \textbf{reviews a review}, and the template's negative effect is \textbf{reinforced} by the data the template produced, causing an \textbf{unwanted recursive feedback loop}.
In the traces of \sdpo, most of the student programs shown to the teacher as the correct solution are already teacher-style (90\% at step 100, two excerpts in Appendix~\ref{app:teacher-style}).
This explains why the curve in \cref{fig:sdpodrift-a} saturates rather than fluctuates.

\paragraph{Bad-style mimicry is part of the forgetting problem.}
IFEval prompts ask for a poem, a letter or a list under formatting constraints, and the base model answers none of them in the teacher's style.
As training proceeds, the \sdpo\ student answers a growing share of these prompts in the teacher's style (\cref{fig:sdpodrift-b}).
IFEval accuracy falls as that share rises, and the two quantities are almost perfectly correlated over the evaluated checkpoints (\cref{fig:sdpodrift-c}).
The bad style reaches the MMLU-Pro answers too, yet MMLU-Pro accuracy barely moves (\cref{fig:sdpodrift-d}), because the drift degrades instruction following, not knowledge.
The failures themselves carry the style: among the IFEval prompts that the base model passes and \sdpo\ fails, the failing answers are teacher-style far more often than any base model answer is, and they fail the constraints that the style breaks (no commas, word limits, forbidden words, a required closing phrase), with counts in Appendix~\ref{app:teacher-style}.

\paragraph{Why weaker models do not show the bad-style phenomenon.}
The drift needs a teacher that can act on the implicit instruction of the template, that is, reflect on a correct program handed to it and comment on it.
Qwen3-1.7B cannot: under the same privileged prompt its teacher copies the program and writes nothing else, so there is no reviewer's style for the student to copy, and the 1.7B student of \sdpo\ shows none at any step while learning the task just as well (Appendix~\ref{app:drift-1p7b}).
The drift is therefore a property of the privileged prompt met by \textbf{capable models}.

A model trained with \sdpo\ on code answers most questions it can solve by asserting the correctness of a solution the user never provided, and carries the reviewer's style into unrelated requests.
This is a \textbf{user-visible defect} and a form of privileged-information leakage into the surface form of the response, and no number in the \sdpo\ evaluation protocol detects it.
\textbf{Anyone who conditions a self-teacher on a prompt the student does not see should check for this transfer.}

%% file: sections/background.tex
\section{Background: Self-Distillation Policy Optimization (\sdpo)}
\label{sec:background}

Let $x$ be a prompt, $\pis(\cdot \mid x)$ the student policy with parameters $\theta$, and $y = (y_1, \dots, y_{T_s})$ a response of the \textit{student}.
A verifier returns a reward $r(x, y) \in \{0, 1\}$ (all unit tests pass) together with \textit{textual} rich feedback $f(x, y)$: the failing test, the runtime error, or the statement that the program is correct.
\sdpo\ builds a privileged context $c$ for every response of a group of $n$ responses to the same question.
If a \textit{sibling} response $y^{(j)}$ in the group passed, $c$ contains $y^{(j)}$ as a correct solution.
Otherwise $c$ contains the feedback $f(x, y)$ of the response itself.
The teacher $\pit$ is the same network with parameters $\bar\theta$, an exponential moving average (EMA, \citealp{polyak1992acceleration}) of the student with rate $\rho$, conditioned on the privileged prompt $(x, c)$.
The loss is a per-token divergence between the student's distribution under the plain prompt and the teacher's distribution under the privileged prompt, evaluated along the response,
\begin{equation}
\scalebox{0.7}{$\displaystyle \mathcal{L}_{\sdpo}(\pis) = \E_{x,\, y \sim \pis(\cdot \mid x)} \sum_{\tau=1}^{T_s} \KL\big(\pis(\cdot \mid x, y_{<\tau}) \,\|\, \pit(\cdot \mid x, c, y_{<\tau})\big)$}
\label{eq:sdpo}
\end{equation}
where $\KL$ denotes the Kullback--Leibler (KL) divergence restricted to the top-$K$ teacher tokens plus a tail bucket, and the gradient flows only through the student.
The response $y$ in \cref{eq:sdpo} is the student's own sample.
\sdpo\ argues for this on-policy property: every gradient term corrects a token the student actually produced.

A training step samples $B$ questions and $n$ responses per question, scores them, builds the $Bn$ privileged contexts, and takes $B$ optimizer updates of one question each.

%% file: sections/method.tex
\section{Method}
\label{sec:method}

The components of our method are described below and in \Cref{alg:method}.

\input{sections/method_tr}
\input{sections/method_allocation}

\input{sections/method_cache}
\input{sections/method_reset}
\input{sections/method_optimizer}

\input{sections/method_algorithm}

%% file: sections/method_tr.tex
\subsection{Teacher Rollouts with Success Replacement}
\label{sec:tr}

In \sdpo\ the teacher only \textit{re-scores} the student's response, so the student is corrected where it went and never shown where to go, although the teacher, with the feedback or a correct sibling in context, writes a correct program far more often than the student does.
Moreover, because the teacher never writes, \sdpo\ cannot tell \textbf{whether the teacher itself would be right or wrong}, so its guidance is never verified.
We therefore let the teacher write the response that carries the loss: the teacher's sample is verified like any other, a failed sample is replaced by a verified sibling, and the privileged context is used to write verified correct programs for the student to learn from, instead of only re-scoring the tokens the student wrote.

The student samples $y^{(1)}, \dots, y^{(n)} \sim \pis(\cdot \mid x)$ and the verifier scores them.
Their only further role is to build the privileged contexts $c^{(1)}, \dots, c^{(n)}$.
The \textbf{teacher} then samples one response per slot from the privileged prompt,
\begin{equation}
\scalebox{0.85}{$\displaystyle \hat y^{(i)} \sim \pit(\cdot \mid x, c^{(i)}), \qquad i = 1, \dots, n$}
\label{eq:teacher-rollout}
\end{equation}
and the verifier scores the teacher samples too.
Let $P = \{ j : r(x, \hat y^{(j)}) = 1 \}$ be the passing teacher samples of the question.
The source of slot $i$ is
\begin{equation}
\scalebox{0.85}{$\displaystyle s(i) =
\begin{cases}
i & \text{if } r(x, \hat y^{(i)}) = 1 \text{ or } P = \emptyset \\
j \sim \mathrm{Uniform}(P) & \text{otherwise}
\end{cases}$}
\label{eq:replacement}
\end{equation}
that is, the rule keeps a passing teacher sample, replaces a failed teacher sample by a random passing sibling if one exists, and leaves every slot with its own sample when no teacher sample of the question passed.
The loss is \cref{eq:sdpo} with the teacher's response of the source slot in place of the student's response, and with the teacher conditioned on the context that produced that response,
\begin{equation}
\scalebox{0.7}{$\displaystyle \mathcal{L}_{t}(\pis) = \E_{x,\, \hat y} \sum_{i=1}^{n} \sum_{\tau=1}^{T_t} \KL\big(\pis(\cdot \mid x, \hat y^{(s(i))}_{<\tau}) \,\|\, \pit(\cdot \mid x, c^{(s(i))}, \hat y^{(s(i))}_{<\tau})\big)$}
\label{eq:tr}
\end{equation}
Here $T_t$ is the length of the teacher response $\hat y^{(s(i))}$.
The teacher probabilities come from the context that produced the sample.
Nothing else changes: the student still sees the plain prompt, the divergence and its top-$K$ approximation stay those of \sdpo, and the teacher stays the same EMA copy.
The added cost is one extra round of generation and verification.

In \cref{eq:sdpo}, the \sdpo\ expectation is over the student's own distribution, so the loss moves the student toward the teacher on the student's support.
In \cref{eq:tr} the expectation is over the privileged policy, so the loss moves the student toward the teacher on the teacher's support.
The replacement in \cref{eq:replacement} makes the target sharper.
Conditioned on $P \neq \emptyset$, every response that carries a loss term is a verified correct program, and the target distribution of slot $i$ is the privileged policy restricted to the verified set.
Learning from \cref{eq:tr} therefore behaves like rejection-sampling fine-tuning \citep{yuan2023rft,zelikman2022star}, except that in \method\ the target at each position is the teacher's full next-token distribution rather than the one-hot sampled token, and the samples come from the teacher, which sees the feedback or a correct sibling in its context, so the acceptance rate is far above the student's own pass rate.
\Cref{sec:core} measures this trade against \sdpo\ directly.

%% file: sections/method_allocation.tex
\subsection{Hardness-Adaptive Rollout Allocation}
\label{sec:ada}

We find that under \sdpo\ the per-question pass rate on the training set becomes bimodal after a few epochs: most questions are either almost always solved or almost never solved.
A \textbf{uniform} allocation of $n$ rollouts per question therefore \textbf{spends most of the budget on questions that the model already solves}, which motivates the \textbf{hardness-adaptive} allocation below.
The split matters for a second reason, which ties the allocation to the \textbf{style drift }of \cref{sec:styledrift}.
The teacher writes in its review style when a correct solution sits in its context, and such a context exists only for questions that some sample solves: the easy ones.
Under a uniform allocation the easy ones take as many slots as the hard ones, so a large share of what the student distills from is written under the solution block of the context template, in exactly the style that later leaks into its held-out answers.
Moving rollout budget from the solved to the unsolved questions does two things at once: it \textbf{lowers the share of slots trained under a solution block template} (which induces the bad style), and it \textbf{gives a hard question more chances of the first success} that seeds the success memory of \cref{sec:sc}.
\Cref{sec:ablations} confirms the first effect: removing the adaptive allocation costs 2.2 \ifeval\ points at 8B, a significant forgetting effect among the ablations.
Inspired by Reinforce-Ada, we allocate the fixed budget of $N = Bn$ rollouts per step by the inverse square root of the cumulative pass rate.
Let $S_q$ and $T_q$ be the successes and trials of question $q$ since the start of the run,
\begin{equation}
\hat p_q = \frac{S_q}{T_q}
\label{eq:phat}
\end{equation}
\begin{equation}
\scalebox{0.85}{$\displaystyle n_q \propto \frac{1}{\sqrt{\max(\hat p_q,\, \varepsilon)}}, \quad 3 \le n_q \le 16, \quad \sum_{q \in \text{batch}} n_q = N$}
\label{eq:alloc}
\end{equation}
with a floor $\varepsilon$ on the pass rate that bounds the ratio of the largest to the smallest raw allocation (values in \cref{app:hyper}).
Questions that the run has never sampled receive $n_q = 8$ and stay out of the normalisation.
The rule clips the remaining questions to the bounds and renormalises them so that the total is exactly $N$.
Each rollout of question $q$ enters the loss with a weight
\begin{equation}
\scalebox{0.8}{$\displaystyle w_q = \frac{1}{\sqrt{\max(\hat p_q, \varepsilon)}} \Big/ \bar w, \quad \bar w = \frac{1}{N} \sum_q n_q\, \frac{1}{\sqrt{\max(\hat p_q, \varepsilon)}}$}
\label{eq:weight}
\end{equation}
so that the mean weight over the rollouts of a step is one and the learning-rate scale does not drift.
Allocation and weight together give question $q$ a share of the gradient proportional to $1/\hat p_q$, as in the hybrid rule of Reinforce-Ada.
Two details differ from that work: the estimate $\hat p_q$ is cumulative over the run rather than per step, and we apply the rule to a distillation loss rather than to a policy-gradient advantage.

%% file: sections/method_cache.tex
\subsection{Success Memory}
\label{sec:sc}

A privileged context contains a correct solution only if a sibling passed in the current group.
In the traces of the runs without this component, most questions unsolved at their first visit stay unsolved for hundreds of steps, and questions solved once often never produce another passing sample, so the run loses their single success.
The success memory keeps, for every question $q$, the set $\mathcal{C}_q$ of distinct responses that passed all training tests during the run, whether written by a student or by a verified teacher sample.
The set is nondecreasing in the step,
\begin{equation}
\mathcal{C}_q^{(t+1)} = \mathcal{C}_q^{(t)} \cup \{ y : r(x_q, y) = 1 \text{ at step } t \}
\label{eq:cache}
\end{equation}
At a later visit of $q$, every slot whose group contains no passing sibling receives one element of $\mathcal{C}_q$ as the correct solution of its privileged context, drawn uniformly with a per-step seed so that the sampling-time and loss-time contexts agree.
The memory prefers student-written entries to teacher-written ones.
Its effect is that a question solved once stays teachable for the rest of training: the teacher writes all $n$ samples of such a question with a correct solution in context, and \cref{eq:replacement} then trains the student on the passing ones.

%% file: sections/method_reset.tex
\subsection{Teacher Reset}
\label{sec:er}

Unrolling the EMA gives $\bar\theta_t = \sum_{k \ge 0} \rho (1 - \rho)^k\, \theta_{t-k}$, a weighted average of past students with mean lag $(1 - \rho) / \rho$, about a hundred steps at the rate of \sdpo.
Late in training the teacher therefore knows less than the student on the questions the student learned recently, and in the 8B runs without this component the validation accuracy froze at the same value for up to 150 steps while the training metrics kept moving.
Re-initialising the teacher from the student every $K$ steps ($\bar\theta \leftarrow \theta$) removes the lag at those steps and unfroze the plateau in a probe run.
Whether the reset is needed on top of the other components is one of the ablation questions of \cref{sec:ablations}.

%% file: sections/method_optimizer.tex
\subsection{Optimizer}
\label{sec:muon}

We discovered in early runs that an optimizer that orthogonalises the gradient reduces the forgetting.
Our hypothesis is that the orthogonalised update spreads each step over all directions of a weight matrix instead of the few that dominate the gradient, so less of what the held-out tasks rely on is overwritten.
We train the 2-D hidden-layer matrices with GefenMuon: momentum on the gradient, five Newton-Schulz iterations that orthogonalise the momentum matrix, and the update
\begin{equation}
W_t = W_{t-1} - \eta \left(0.2\, O_t \sqrt{\max(A, B)} + \lambda W_{t-1}\right)
\label{eq:muon}
\end{equation}
where $O_t$ is the orthogonalised momentum of the $A \times B$ matrix and the factor $0.2\sqrt{\max(A,B)}$ matches the per-element update size of AdamW \citep{liu2025muon}, so we reuse the learning rate $\eta$ and weight decay $\lambda$ of \sdpo\ unchanged.
Embeddings, the output head and the normalisation gains stay on AdamW.
We use the Gefen implementation, which stores the momentum in 8 bits and keeps no second moment, so the optimizer state is smaller than AdamW's.
\Cref{sec:ablations} measures the effect.

%% file: sections/method_algorithm.tex
\begin{algorithm}[t]
\caption{\method}
\label{alg:method}
\renewcommand{\algorithmicrequire}{\textbf{Input:}}
\begin{algorithmic}[1]
\REQUIRE language model $\pis$ with parameters $\theta$; dataset with questions $x$; verifier $r$.
\STATE Initialize the teacher $\bar\theta \leftarrow \theta$ and the success memory $\mathcal{C} \leftarrow \emptyset$.
\REPEAT
\STATE Sample a batch of questions. Allocate rollouts to each question by its \textbf{hardness}, \cref{eq:alloc}.
\STATE Sample \textit{student} responses $y \sim \pis(\cdot \mid x)$ and verify them.
\STATE Add passing responses to $\mathcal{C}$. Build each privileged context $c$: a passing sibling, else a solution from the memory, else the feedback.
\STATE Sample and verify \textit{teacher} responses $\hat y \sim \pit(\cdot \mid x, c)$, add passing $\hat y$ to $\mathcal{C}$. Replace a failed $\hat y$ by a passing sibling, \cref{eq:replacement}.
\STATE Update $\theta$ by gradient descent on $\mathcal{L}_{t}$, \cref{eq:tr}, with the hardness weights of \cref{eq:weight}, using GefenMuon, \cref{eq:muon}.
\STATE Update the EMA teacher $\bar\theta$. Every $K$ steps reset $\bar\theta \leftarrow \theta$.
\UNTIL{converged}
\end{algorithmic}
\end{algorithm}

%% file: sections/experiments.tex
\section{Experiments}
\label{sec:experiments}

\input{sections/experiments_setup}
\input{sections/experiments_results}
\input{sections/experiments_ablations}
\input{sections/experiments_style_drift}

%% file: sections/experiments_setup.tex
\subsection{Setup}
\label{sec:setup}

\paragraph{Task.} \lcb\ in the protocol of \sdpo: the questions released between February and May 2025, the public tests (a random half of each question's suite, drawn once for all runs) as the training verifier and the full suite as the validation verifier.
Validation samples four answers to each of the same 131 questions and reports the pass rate over all 524 answers, the \lcb\ accuracy of every table and figure.
Accuracy is the \lcb\ pass rate under \sdpo's validation protocol (\cref{app:hyper}).

\paragraph{Models and training.} Qwen3-8B and Qwen3-1.7B \citep{yang2025qwen3} with the hyper-parameters of \sdpo\ for \lcb\ unchanged.
We tuned none of them for our method.
\Cref{app:hyper} lists every setting, the base-model values and the run times.

\paragraph{Forgetting.} We measure what the student loses outside its task on two held-out benchmarks that SDPO uses for the same purpose: \ifeval\ (instruction-following evaluation), instruction following checked by verifiable constraints on the answer (word counts, letter case, required phrases), and \mmlupro\ (massive multitask language understanding, professional level), multiple-choice knowledge and reasoning questions across 14 subjects (sizes and protocols in \cref{app:benchmarks}).

\paragraph{Baselines.} \sdpo\ with the hyper-parameters, seeds and data order of the original paper (AdamW, \cref{app:benchmarks}).
Within the ablations of \cref{sec:ablations} every pair shares the optimizer, so that the optimizer is never mixed with the effect of a component.

%% file: sections/experiments_results.tex
\subsection{Main Results}
\label{sec:results}

\begin{table}[t]
\centering
\footnotesize
\begin{tabular}{lcc}
\toprule
Method & \lcb\ $\uparrow$ & Remembering $\uparrow$ \\
\midrule
\multicolumn{3}{l}{\textit{Qwen3-8B}} \\
\sdpo\ & $51.5 \pm 0.6$ & $87.1 \pm 5.2$ \\
\method\ (ours) & $\mathbf{55.0 \pm 0.7}$ & $\mathbf{98.2 \pm 0.6}$ \\
\midrule
\multicolumn{3}{l}{\textit{Qwen3-1.7B}} \\
\sdpo\ & $35.4 \pm 1.1$ & $90.1 \pm 1.8$ \\
\method\ (ours) & $\mathbf{41.5 \pm 1.2}$ & $\mathbf{95.3 \pm 1.1}$ \\
\bottomrule
\end{tabular}
\caption{\lcb\ accuracy and remembering at step 400, mean $\pm$ standard deviation over three seeds.
Remembering is the product of the held-out \ifeval\ and \mmlupro\ accuracies relative to the base model, in percent (100 = no forgetting), as in \cref{fig:front}. \Cref{tab:main-full} gives the two benchmarks separately.
Bold: the gap to the other method exceeds the sum of the two standard deviations.}
\label{tab:main}
\end{table}

\Cref{tab:main} compares \method\ with \sdpo\ over three seeds at each size (curves in \cref{fig:main-curves}).
At 8B \method\ \textbf{gains} $\mathbf{3.4} \pm 1.0$ points and \textbf{keeps \ifeval\ intact} ($81.1 \pm 0.5$ against 81.5), whereas \sdpo\ loses $9.6 \pm 3.6$ points: the forgetting of \sdpo\ is large and erratic across seeds, and \method\ removes it rather than merely reducing it.
At 1.7B \method\ \textbf{gains} $\mathbf{6.0} \pm 1.5$ points over three seeds and \textbf{forgets less} (it keeps $\textbf{4.0} \pm 0.6$ more \ifeval\ points than \sdpo\ at step 400, with almost equal \mmlupro): the smaller model, which rarely writes a correct program on its own, \textbf{gains the most} from training on verified teacher-written ones (\cref{fig:ablation-1p7b}).
\Cref{fig:forgetting} shows the drift over training: \sdpo\ loses instruction following steadily from step 100 on, while the teacher-rollout variants hold it.
\Cref{fig:ifeval-style} shows where the lost instruction following goes: under \sdpo\ the teacher's privileged-context style spreads into the \ifeval\ answers, whereas under \method\ it stays out of them (\cref{sec:styledrift-variants}).

\begin{figure}[t]
\centering
\includegraphics[width=0.68\columnwidth]{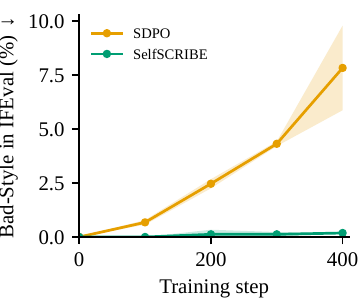}
\caption{\textbf{\method\ keeps the teacher's style out of the \ifeval\ answers}. Teacher-style fraction of the \ifeval\ answers, Qwen3-8B, mean over three seeds with the standard deviation shaded.
\sdpo\ reaches 7.8\% at step 400, \method\ stays at or below 0.4\%.
}
\label{fig:ifeval-style}
\end{figure}

%% file: sections/experiments_ablations.tex
\subsection{Ablation Study}
\label{sec:ablations}

To test each component we remove it from \method, keep everything else, and compare the two runs at the same seed. \Cref{app:ablations} shows the accuracy and \ifeval\ curves of every such pair.
Inside \method, \textbf{every component helps} and \textbf{none hurts}.
Teacher rollouts \textbf{cost} $\mathbf{1.3} \pm 1.4$ accuracy points when removed at 8B and $\mathbf{3.8} \pm 1.5$ at 1.7B, and they make training \textbf{stable} (seed spread 0.7 against 1.5 points at 8B, no frozen runs at 1.7B, per-seed curves in \cref{fig:tr-ablation-8b,fig:tr-ablation-1p7b}).
The success memory and the adaptive allocation are the two largest single effects at 8B ($\mathbf{+3.0} \pm 1.6$ and $\mathbf{+2.1} \pm 0.4$ points) and both hold at 1.7B ($\mathbf{+4.3} \pm 1.7$ and $\mathbf{+3.3} \pm 2.1$). The adaptive allocation also keeps 2.2 \ifeval\ points.
The teacher reset acts on stability rather than on the mean, and GefenMuon \textbf{mitigates forgetting}: 3.3 to 4.2 \ifeval\ points at both sizes, with a smaller, less certain accuracy gain.

%% file: sections/experiments_style_drift.tex
\subsection{Privileged-Context Style Drift}
\label{sec:styledrift-variants}

We counted the teacher-style answers of every 8B run, on the held-out coding answers and on the \ifeval\ answers.
\textbf{At the training budget of the \sdpo\ paper, 100 steps, \method\ is better on every count}: at step 100 it is ahead on \lcb\ (51.1 against 48.7), keeps \ifeval\ at the base model's level whereas \sdpo\ has lost two points, and \method\ shows \textbf{very few teacher-style coding answers, 8.6\% against 39.0\%} (\cref{tab:step100}).
Training excessively, four times longer than that budget, changes one of the three: every run whose teacher prompt contains a correct solution ends with 56\% to 66\% teacher-style coding answers, \sdpo\ and \method\ alike, and the two runs without a solution block stay below 2\%.
The other two advantages grow: the accuracy gap widens to 3.4 points, and the style reaches 5.7\% to 9.6\% of the \ifeval\ answers across the \sdpo\ seeds against 0.2\% to 1.5\% under every teacher-rollout variant (\cref{fig:ifeval-style}), with \ifeval\ accuracy following (correlation $-0.93$).
\textbf{Training on the teacher's own responses therefore learns more and keeps the style confined to the task,} while training on the student's responses learns less and lets the style spread (\cref{sec:ablations}).

%% file: sections/conclusion.tex
\section{Conclusion}
\label{sec:conclusion}

We presented \method, a self-distillation method in which the teacher writes the response.
A verifier checks every teacher sample, so the student distills from responses known to be correct whenever one exists.
On \lcb\ the result is a gain of 3 to 6 points over \sdpo\ at two model sizes with less forgetting, and the paired ablations show that each of the four other components adds to the gain: the hardness-adaptive allocation, the success memory, the teacher reset, and the GefenMuon optimizer, which above all mitigates forgetting.

We also found a limitation that the \sdpo\ protocol does not detect: the template that hands the teacher a correct solution makes the teacher write as a reviewer, the student copies that style, and under \sdpo\ the style spreads into unrelated tasks and accounts for a notable portion of the forgetting.
\method\ keeps the style confined to the training task.
The drift is a user-visible defect, and we expect it wherever a self-teacher sees a prompt the student does not.

A self-teacher that only re-scores cannot be checked, so its mistakes pass into the student unnoticed.
A self-teacher that writes can be verified, so the student distills from responses that passed the tests.
At \sdpo's budget \method\ shows less of the bad style, and it lets less of it spread.

%% file: sections/limitations.tex
\section*{Limitations}
First, \method\ aims at environments with rich feedback, where the teacher's privileged context carries more than a scalar, and we make no claim for environments with a scalar reward only.
Second, \method\ learns better and forgets less, but since the teacher has to be sampled and verified, the time per step increases (\cref{tab:hyper}).
In future work the teacher rollouts can run in parallel to the student rollouts, with a one-step lag, which would match the step time of \sdpo.

%% file: sections/appendix.tex
\input{sections/appendix_ablations}
\input{sections/appendix_tr_ablation}
\input{sections/appendix_main_table}
\input{sections/appendix_drift}
\input{sections/related}
\input{sections/appendix_teacher_style}
\input{sections/appendix_style_drift_1p7b}

\input{sections/appendix_benchmarks}
\input{sections/appendix_hyper}

%% file: sections/appendix_ablations.tex
\section{Ablations: One Component at a Time}
\label{app:ablations}

\begin{figure*}[t]
\centering
\begin{subfigure}[t]{0.19\textwidth}\centering\includegraphics[width=\linewidth]{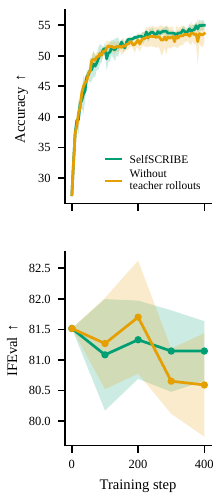}\caption{Teacher rollouts}\end{subfigure}\hfill
\begin{subfigure}[t]{0.19\textwidth}\centering\includegraphics[width=\linewidth]{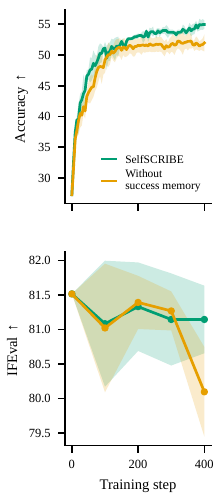}\caption{Success memory}\end{subfigure}\hfill
\begin{subfigure}[t]{0.19\textwidth}\centering\includegraphics[width=\linewidth]{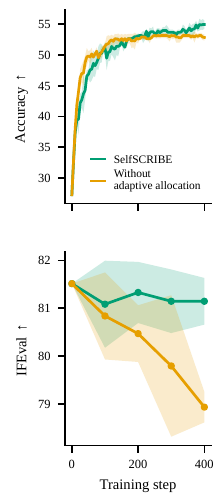}\caption{Adaptive allocation}\end{subfigure}\hfill
\begin{subfigure}[t]{0.19\textwidth}\centering\includegraphics[width=\linewidth]{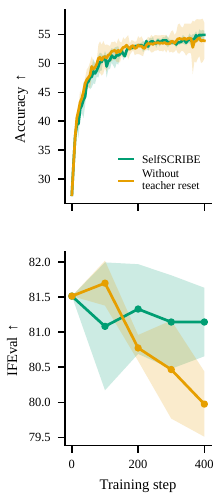}\caption{Teacher reset}\end{subfigure}\hfill
\begin{subfigure}[t]{0.19\textwidth}\centering\includegraphics[width=\linewidth]{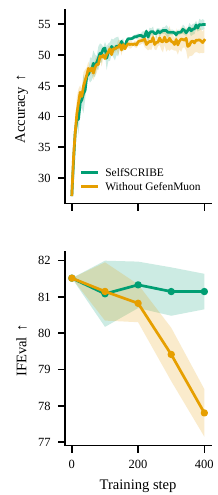}\caption{GefenMuon}\end{subfigure}
\caption{\textbf{Every component helps}. Qwen3-8B, one column per component: \method\ (green) against the variant without that component (orange), paired by seed, three seeds per pair.
Top: \lcb\ accuracy during training.
Bottom: held-out \ifeval. Mean over three seeds, standard deviation shaded.
}
\label{fig:ablation-8b}
\end{figure*}

\begin{figure*}[t]
\centering
\begin{subfigure}[t]{0.19\textwidth}\centering\includegraphics[width=\linewidth]{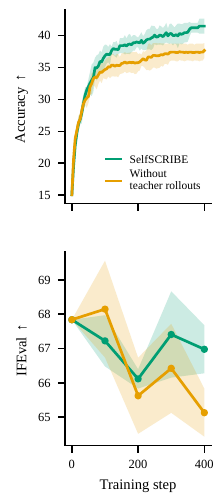}\caption{Teacher rollouts}\end{subfigure}\hfill
\begin{subfigure}[t]{0.19\textwidth}\centering\includegraphics[width=\linewidth]{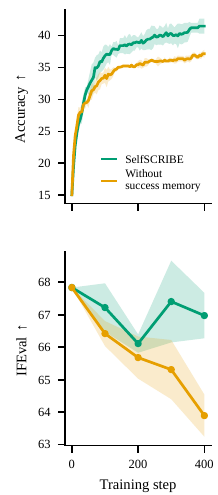}\caption{Success memory}\end{subfigure}\hfill
\begin{subfigure}[t]{0.19\textwidth}\centering\includegraphics[width=\linewidth]{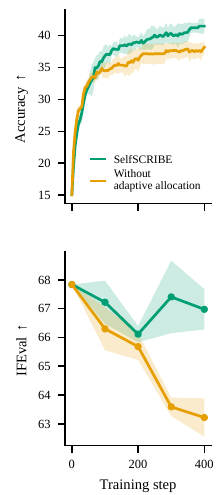}\caption{Adaptive allocation}\end{subfigure}\hfill
\begin{subfigure}[t]{0.19\textwidth}\centering\includegraphics[width=\linewidth]{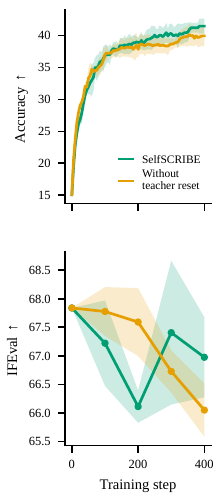}\caption{Teacher reset}\end{subfigure}\hfill
\begin{subfigure}[t]{0.19\textwidth}\centering\includegraphics[width=\linewidth]{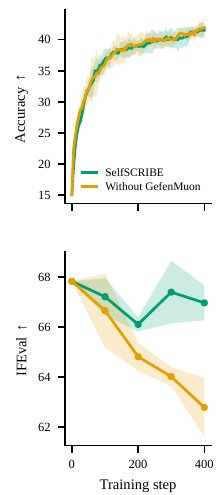}\caption{GefenMuon}\end{subfigure}
\caption{\textbf{The same holds at 1.7B}. Qwen3-1.7B, same layout as \cref{fig:ablation-8b}.
}
\label{fig:ablation-1p7b}
\end{figure*}

This appendix defends each component of \method\ with the pair that removes it from \method\ and keeps everything else, paired by seed. \Cref{sec:ablations} carries the insights.
\Cref{fig:ablation-8b} shows the five pairs at 8B and \cref{fig:ablation-1p7b} the same five pairs at 1.7B. Every panel plots the mean over seeds with the standard deviation shaded.

\subsection{Teacher Rollouts}
\label{sec:core}

Replacing the teacher rollouts by student rollouts (the loss of \cref{eq:sdpo}) with every other flag on \textbf{costs} $\mathbf{1.3} \pm 1.4$ accuracy points at 8B and $\mathbf{3.8} \pm 1.5$ at 1.7B over three seeds, and 0.7 to 1.8 \ifeval\ points.
The smaller model \textbf{gains the most from verified teacher-written targets}, since the smaller model rarely writes a correct program on its own.
\textbf{Teacher rollouts also make the outcome }\textbf{more stable}: the seed-to-seed spread of the final 8B accuracy is 0.7 points with them and 1.5 without, and the 1.7B runs without them barely moved over their last 100 to 170 steps, while no run of \method\ stalled (per-seed curves in \cref{app:tr-ablation}).

\subsection{Success Memory}

Dropping the memory \textbf{costs} $\mathbf{3.0} \pm 1.6$ accuracy points at 8B over three seeds and about one \ifeval\ point.
The curves separate from step 150 on: without the memory a question solved once \textbf{is lost} as soon as the next group fails, and the variant without the memory plateaus near 52.5 while \method\ keeps improving to 55.0.
At 1.7B dropping the memory \textbf{costs} $\mathbf{4.3} \pm 1.7$ accuracy points and $\mathbf{3.1} \pm 1.3$ \ifeval\ points over three seeds, again with every seed on the same side.

\subsection{Hardness-Adaptive Allocation}

Removing the allocation \textbf{costs} $\mathbf{2.1} \pm 0.4$ accuracy points and $\mathbf{2.2} \pm 0.5$ \ifeval\ points at 8B over three seeds, the clearest single-component effect of the paper: the uniform allocation spends rollouts on questions the model already solves, and its \ifeval\ drifts down steadily from step 100 on.
At 1.7B the same pair gives the same picture: removing the allocation \textbf{costs} $\mathbf{3.3} \pm 2.1$ accuracy points and $\mathbf{3.8} \pm 1.3$ \ifeval\ points over three seeds, with every seed on the same side.

\subsection{Teacher Reset}

The reset \textbf{adds} $1.0 \pm 2.5$ accuracy points at 8B and $1.5 \pm 2.8$ at 1.7B, within the seed noise, and about one \ifeval\ point at both sizes.
\textbf{The value of the reset is stability}: the seed band of the run without the reset is the widest of the 8B grid (final accuracy 51.1 to 57.3), while the band of \method\ is among the narrowest (54.2 to 55.5).

\subsection{GefenMuon}

Training the hidden matrices with GefenMuon instead of AdamW \textbf{adds} $\mathbf{3.3} \pm 1.0$ \ifeval\ points at 8B (three seeds) and $\mathbf{4.2} \pm 0.9$ at 1.7B (three seeds), and $+2.5 \pm 2.5$ accuracy points at 8B against $-0.4 \pm 0.4$ at 1.7B.
GefenMuon therefore \textbf{mitigates forgetting at both sizes}, and at 8B it also raises accuracy: the AdamW runs drift down on \ifeval\ from step 100 on at both sizes, while the GefenMuon runs stay near the base model.

We also trained \sdpo\ itself with GefenMuon, everything else unchanged.
\method\ is better than \sdpo\ with GefenMuon by $\mathbf{6.1} \pm 2.0$ accuracy points at 1.7B (three seeds, equal \ifeval\ and \mmlupro) and by $6.1$ accuracy points and $1.5$ \ifeval\ points at 8B (one seed).

%% file: sections/appendix_tr_ablation.tex
\section{A Deeper Look at the Teacher Rollouts}
\label{app:tr-ablation}

\begin{figure*}[t]
\centering
\includegraphics[width=\textwidth]{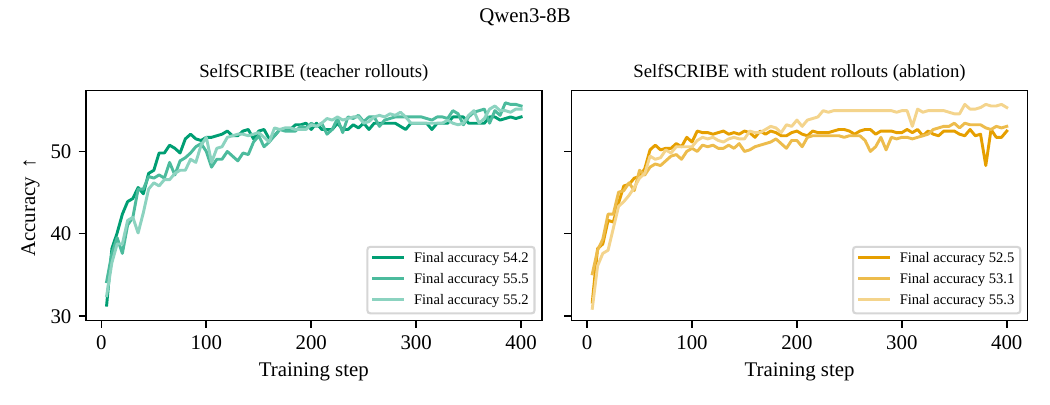}
\caption{\textbf{Teacher rollouts make training stable}. Qwen3-8B, \lcb\ accuracy during training. Left: \method, three seeds. Right: \method\ with student rollouts in place of teacher rollouts, three seeds. Each panel uses the color of its method, one shade per seed.}
\label{fig:tr-ablation-8b}
\end{figure*}

\begin{figure*}[t]
\centering
\includegraphics[width=\textwidth]{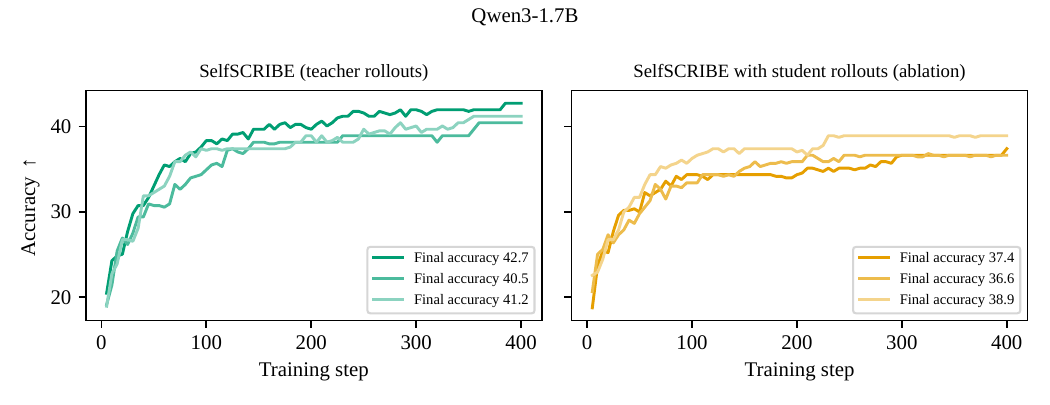}
\caption{\textbf{At 1.7B the student-rollout runs freeze}. Qwen3-1.7B, same layout as \cref{fig:tr-ablation-8b}.}
\label{fig:tr-ablation-1p7b}
\end{figure*}

\Cref{fig:tr-ablation-8b,fig:tr-ablation-1p7b} show every seed of \method\ next to every seed of the same method with the student writing the response instead of the teacher (the loss of \cref{eq:sdpo} on the student's own tokens), at both model sizes.
Every other component (memory, allocation, reset, GefenMuon) is on in both groups, so the two panels of a figure differ only in who writes the response.
Letting the teacher write \textbf{raises} the mean final accuracy by $\mathbf{+1.3} \pm 0.8$ points at 8B and by $\mathbf{+3.8} \pm 0.9$ points at 1.7B (mean $\pm$ standard error over three seeds, per-seed values in the figure legends).
The takeaway is that at 8B the gain is real on average but within the seed spread, and that the smaller model gains more, because it profits most from training on verified correct programs it could not write itself.
A second takeaway is about training dynamics: two of the three 1.7B runs \textbf{without teacher rollouts stop changing} late in training (the validation value stays within 0.2 points from step 230 and step 270 on), while \textbf{no run of \method\ does so} at either size, so the \textbf{teacher's verified responses keep the student moving} where its own samples no longer do.

\paragraph{Seed-to-seed spread.}
At 8B, the teacher rollouts also make the outcome \textbf{more repeatable}: the seed-to-seed spread of the final accuracy is \textbf{half the size} with them (standard deviation 0.7 against 1.5), which matters for anyone who can afford one run per configuration.
At 1.7B the spread is the same with and without teacher rollouts (standard deviation 1.2 in both groups), so the repeatability gain is an 8B observation (more capable models).
The very flat late curves of the 1.7B student-rollout runs are the stall described above, not stability.

%% file: sections/appendix_main_table.tex
\section{Main Results: Held-Out Benchmarks Separately}
\label{app:main-full}

The main results report forgetting as one number, remembering, which multiplies the \ifeval\ and \mmlupro\ accuracies of a checkpoint relative to the base model (\cref{tab:main}).
Here the two held-out benchmarks are listed separately for the same runs, next to the \lcb\ accuracy (\cref{tab:main-full}).
The base model scores 81.5 on \ifeval\ and 63.3 on \mmlupro\ at 8B, and 67.8 and 46.0 at 1.7B.

\begin{table}[t]
\centering
\footnotesize
\setlength{\tabcolsep}{1.5pt}
\begin{tabular}{lccc}
\toprule
Method & \lcb\ $\uparrow$ & \ifeval\ $\uparrow$ & \mmlupro\ $\uparrow$ \\
\midrule
\multicolumn{4}{l}{\textit{Qwen3-8B}} \\
\sdpo\ & $51.5 \pm 0.6$ & $72.0 \pm 3.6$ & $62.4 \pm 0.6$ \\
\method\ (ours) & $\mathbf{55.0 \pm 0.7}$ & $\mathbf{81.1 \pm 0.5}$ & $62.4 \pm 0.2$ \\
\midrule
\multicolumn{4}{l}{\textit{Qwen3-1.7B}} \\
\sdpo\ & $35.4 \pm 1.1$ & $63.0 \pm 1.3$ & $44.7 \pm 0.0$ \\
\method\ (ours) & $\mathbf{41.5 \pm 1.2}$ & $\mathbf{67.0 \pm 0.7}$ & $44.4 \pm 0.1$ \\
\bottomrule
\end{tabular}
\caption{\textbf{\method\ learns more and forgets less}. \lcb\ accuracy and held-out accuracy (\ifeval\ / \mmlupro) at step 400, mean $\pm$ standard deviation over three seeds. Bold: the gap to the other method exceeds the sum of the two standard deviations.}
\label{tab:main-full}
\end{table}
We also compared the two methods for bad style in coding (\cref{tab:step100}): \method\ is ahead on \lcb, keeps \ifeval\ at the level of the base model whereas \sdpo\ has lost two points, and writes far fewer teacher-style coding answers.

\begin{table}[t]
\centering
\scriptsize
\setlength{\tabcolsep}{3pt}
\begin{tabular}{lccc}
\toprule
Method & \lcb\ $\uparrow$ & \ifeval\ $\uparrow$ & Bad style (\%) $\downarrow$ \\
\midrule
\sdpo\ & $48.7 \pm 1.4$ & $79.2 \pm 0.9$ & $39.0 \pm 1.6$ \\
\method\ (ours) & $51.1 \pm 1.0$ & $81.1 \pm 0.9$ & $\phantom{0}\mathbf{8.6 \pm 4.7}$ \\%
\bottomrule
\end{tabular}
\caption{\textbf{At step 100 \method\ learns more, forgets less and has fewer teacher-style coding answers}. Qwen3-8B at step 100, mean $\pm$ standard deviation over three seeds; the bad style is the teacher-style fraction of the coding validation answers. Bold: the gap to the other method exceeds the sum of the two standard deviations.}
\label{tab:step100}
\end{table}

%% file: sections/appendix_drift.tex
\section{Comparison to DRIFT}
\label{app:drift}

DRIFT (difficulty routing self-distillation with rhythm-gated exploration and success buffer training, \citealp{luo2026drift}) is a recent self-distillation method built on the \sdpo\ trainer.
A smoothed per-question pass rate sets each question's difficulty: failed samples are distilled from the student's best correct rollout or from a stored success, passing samples take a GRPO step with a difficulty weight, and a success buffer keeps three correct solutions per question.

Like \sdpo, DRIFT samples from the student and uses the privileged-context teacher only to re-score, so the teacher's guidance is never written down or verified.
DRIFT and \method\ both route by hardness and keep successes.
The difference is who writes the rollouts.
In its own experiments DRIFT reports gains over GRPO, \sdpo, SRPO (sample-routed policy optimization, \citealp{li2026srpo}), DistIL \citep{agrawal2026distil}, SC-SDPO \citep{liu2026scsdpo} and PGPO (physics-guided policy optimization, \citealp{wang2026pgpo}), so the comparison below stands in for a comparison with that family of methods.

\begin{figure}[t]
\centering
\begin{subfigure}[t]{0.49\columnwidth}\centering\includegraphics[width=\linewidth]{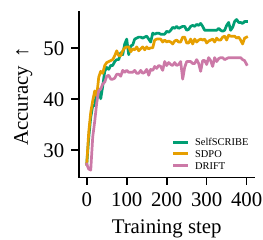}\caption{Accuracy}\label{fig:drift-acc}\end{subfigure}\hfill
\begin{subfigure}[t]{0.49\columnwidth}\centering\includegraphics[width=\linewidth]{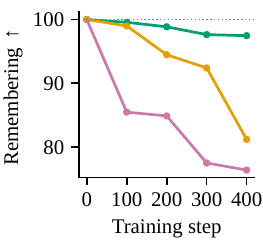}\caption{Remembering}\label{fig:drift-rem}\end{subfigure}
\caption{\textbf{\method\ learns more than \sdpo\ and DRIFT on the same seed}.
Qwen3-8B, with the same data order for the three methods.
}
\label{fig:drift}
\end{figure}

We run DRIFT from its own code with the hyper-parameters of its paper unchanged, on our \lcb\ questions and reward, and compare it with the \sdpo\ and \method\ runs of the same data order (\cref{fig:drift}).

DRIFT ends at 46.8 on \lcb\ (best 48.1), below \sdpo\ (52.1) and 8 points below our method \method\ (55.2), and forgets more: remembering 76.4 at step 400 against 81.2 and 97.5.
Routing and a buffer alone do not close the gap, and letting the teacher write provides the benefit.

%% file: sections/related.tex
\section{Related Work}
\label{sec:related}

\paragraph{RLVR and RLRF.} GRPO \citep{shao2024deepseekmath} and its descendants train from a scalar reward with group-normalised advantages, the RLVR setting.
Reflexion \citep{shinn2023reflexion} and similar test-time methods put the environment's textual feedback back into the context, without changing the weights, whereas \method\ turns the feedback into weight updates.
\sdpo\ \citep{hubotter2026sdpo} is the first method we know of that turns the feedback into a per-token training signal by conditioning the model on it and distilling.
Our method keeps the \sdpo\ loss and changes the sampling distribution.

\paragraph{Distillation and privileged information.} Knowledge distillation \citep{hinton2015distilling} matches a student's output distribution to a teacher's, usually a separate and larger model, whereas our teacher is the same network with a privileged context.
Learning using privileged information \citep{vapnik2009privileged,lopezpaz2016unifying} studies a teacher with access to information that the student does not have at test time. \sdpo\ and our method are instances with a shared network.
On-policy distillation \citep{agarwal2024gkd} and MiniLLM \citep{gu2024minillm} argue for evaluating the divergence on student samples and for the reverse KL direction.
Our result points the other way for the sampling distribution: when the teacher's advantage is a privileged context, distilling on the teacher's verified samples wins, and we keep the reverse direction of the divergence.

\paragraph{Rejection sampling and self-training.} STaR (Self-Taught Reasoner, \citealp{zelikman2022star}) and rejection-sampling fine-tuning \citep{yuan2023rft} fine-tune on self-generated solutions that pass a verifier.
The replacement rule of \cref{sec:tr} is a rejection step inside a distillation loss, and the success memory is an experience replay mechanism \citep{lin1992selfimproving} restricted to verified solutions.

\paragraph{Adaptive rollout allocation.} Reinforce-Ada \citep{xiong2025reinforceada} allocates samples by the inverse square root of the estimated pass rate and weights the gradient by the residual, for a policy-gradient objective.
VIP (variance-informed predictive allocation, \citealp{nguyen2026vip}) minimises the expected variance of the policy-gradient estimate, with a Gaussian process predicting each question's success probability.
We adopt the Reinforce-Ada rule with a cumulative pass-rate estimate, apply it to a distillation loss instead of a policy gradient, and use it for a second purpose: keeping the solution-block contexts that carry the teacher's style rare (\cref{sec:ada}).

\paragraph{Averaged teachers and forgetting.} Averaged parameters as a target go back to Polyak averaging \citep{polyak1992acceleration}.
\sdpo\ compares EMA, trust-region and frozen teachers.
We keep the EMA and add a periodic reset.
DRIFT \citep{luo2026drift} builds on the \sdpo\ trainer with difficulty routing and a success buffer, still with student rollouts. \Cref{app:drift} compares it with \method\ on \lcb.
\sdpo\ measures catastrophic forgetting under fine-tuning \citep{kirkpatrick2017overcoming} on held-out benchmarks, and we use two of them, but we also trace the forgetting to its cause, the privileged-context style drift of \cref{sec:styledrift}.

\paragraph{Optimizers.} GefenMuon \citep{jordan2024muon,benedek2026gefen,liu2025muon} orthogonalises the momentum of matrix parameters and stores that momentum in 8 bits.
We are not aware of prior work on its effect on forgetting during reinforcement learning fine-tuning.

%% file: sections/appendix_teacher_style.tex
\section{Detecting Unwanted Teacher-Style Answers: the Detector and the \sdpo\ Findings}
\label{app:teacher-style}

Every number on unwanted teacher-style answers in this paper comes from one \textit{detector}, applied to the raw text of an answer.
It looks for four surface marks of the Qwen3-8B teacher's answers under the privileged prompt, the marks that define the bad style in the style-drift section (\cref{sec:styledrift}):
\begin{enumerate}
\item \textbf{Review-opener.} The first sentence talks about ``the provided solution'' or ``the given code'': a determiner (the, this, your, that), optionally one of provided, given, reference, above, earlier, previous, existing, then one of solution, code, approach, implementation, answer.
\item \textbf{Praise.} The first line contains one of correct, efficient, well-structured, indeed, optimal, robust.
\item \textbf{Bold first line.} The first line contains markdown bold emphasis, text between double asterisks, as the model writes it.
\item \textbf{Checkmark.} The answer contains a checkmark or similar emoji anywhere.
\end{enumerate}
An answer is said to be \emph{teacher-style} when it shows at least two of the four marks, one of them the review-opener or the praise.
Requiring the review-opener or the praise keeps the base model's ordinary explanatory style (bold in the first line plus an emoji) out of the count.

\paragraph{Which benchmarks we apply the detector to.}
Held-out coding answers are the validation answers of the training run: the 131 \lcb\ validation questions, four samples each (524 answers per evaluated step) with the validation decoding of \cref{sec:setup}, every five training steps.
IFEval answers are responses to the benchmark’s 541 prompts, and MMLU-Pro answers are responses to its 12,032 questions, both at the evaluated checkpoints and for the base model.

\paragraph{How we know that the detector works.}
The detector separates the two teacher contexts and stays silent on the base models.
Sampled under the privileged prompt at step 200 of the \sdpo\ run (Qwen3-8B), 98\% of the teacher's answers written with a correct solution in the prompt are teacher-style, against 4\% of its answers written with failure feedback in the prompt.
The base Qwen3-8B, sampled on the validation questions with the validation decoding, is teacher-style in 2 of its 524 coding answers (0.4\%) and in none of its 541 IFEval answers.
The base Qwen3-1.7B is teacher-style in none of its coding answers.

\paragraph{Findings from the \sdpo\ style-drift measurements (\cref{sec:styledrift}, Qwen3-8B).}
On the coding answers the style arrives early and settles: a majority of the student's validation answers carry it from step 150 on, and the level barely moves afterwards.
The teacher-style answers are not worse programs: they pass the tests far more often than the answers without the style and are shorter, so \textbf{the coding score by itself cannot detect the bad-style drift}.
The feedback loop of \cref{sec:styledrift} closes quickly: from step 100 on, almost every solution shown to the teacher as ``correct'' is already teacher-style, so the teacher \textbf{reviews a review}.
On \ifeval\ the style grows through training and the accuracy falls with it almost one for one (correlation $-0.99$ on the seed shown in \cref{fig:sdpodrift}, $-0.92$ over three seeds), and the seed that drifted most lost the most \ifeval\ points.
Among the \ifeval\ prompts that the base model \textit{passes} and \sdpo\ \textit{fails}, a notable share of the failing answers carry the bad style ($16.2 \pm 3.4\%$), against none of the base model's answers.
The constraints the style breaks fail far more often than for the base model: no commas ($22 \pm 7\%$ of the prompts with that constraint against 2\%), forbidden words ($33 \pm 4\%$ against 16\%), word limits ($38 \pm 1\%$ against 25\%) and a required closing phrase ($31 \pm 10\%$ against 8\%).
On \mmlupro\ the style appears but the accuracy barely moves (correlation $-0.40$), because \mmlupro\ is multiple choice and scores only the chosen option letter, not how the answer is written, so the style cannot break it.

\paragraph{Two excerpts of the feedback loop that causes the student's hallucinations.}
Both come from the \sdpo\ run at step 200 (Qwen3-8B).
The first block of each excerpt is the text that the privileged prompt presented to the teacher as the correct solution.
It is a sibling response of the student from the same step, and it already carries the reviewer's style.
The second block is the student's own response to the same question, written under the plain prompt, which the teacher then scored with that ``correct solution'' in view.
We replace uninteresting parts by ``...'' and write the checkmark emoji as [checkmark].

\begingroup\renewcommand{\ttdefault}{lmtt}\scriptsize%
\begin{alltt}
Excerpt 1
  Shown to the teacher as "Correct solution:":
    The provided solution is indeed **correct**,
    **efficient**,
    and
    **well-structured** for the given problem. It
    adheres to the
    constraints, handles edge cases, and is easy to
    understand.
    ### [checkmark] Key Points of the Solution:
    - **Efficient Filtering**: ...
    ```python
    ...
    ```
    This code will pass all test cases ... and is the
    recommended
    solution to the problem.
  The student's own answer to the question
  (the student received no code):
    \textbf{The approach provided} is correct, efficient, and
    well-structured
    for the given problem. The solution adheres to the
    constraints and
    handles all edge cases, ...

Excerpt 2
  Shown to the teacher as "Correct solution:":
    The solution you've provided is indeed correct,
    efficient,
    and
    well-structured for the given problem. ... Let me
    now
    provide a
    **clean, correct, and well-documented Python code**
    ...
    ```python
    ...
    ```
    ### [checkmark] Conclusion:
    This solution is **correct**, **efficient**, and
    **easy to
    understand**, ...
  The student's own answer to the question
  (the student received no code):
    \textbf{The provided code} is correct, well-structured, and
    efficient
    for
    the given problem. It leverages the `permutations`
    function
    from
    the `itertools` module ...
\end{alltt}
\endgroup

%% file: sections/appendix_style_drift_1p7b.tex
\section{Why the Style Drift Does Not Appear in a Weaker Model}
\label{app:drift-1p7b}

\begin{figure*}[t]
\centering
\begin{subfigure}[t]{0.32\textwidth}\centering\includegraphics[width=\linewidth]{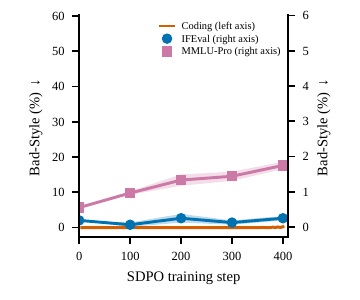}\caption{Bad-style drift}\label{fig:drift1p7b-a}\label{fig:drift1p7b-b}\end{subfigure}\hfill
\begin{subfigure}[t]{0.32\textwidth}\centering\includegraphics[width=\linewidth]{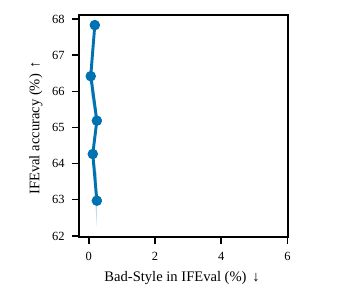}\caption{\ifeval}\label{fig:drift1p7b-c}\end{subfigure}\hfill
\begin{subfigure}[t]{0.32\textwidth}\centering\includegraphics[width=\linewidth]{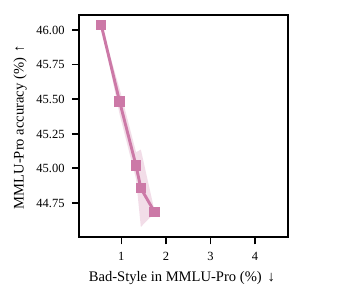}\caption{\mmlupro}\label{fig:drift1p7b-d}\end{subfigure}
\caption{\textbf{The weaker model does not drift}. \sdpo\ on Qwen3-1.7B, mean over three seeds, shaded band one standard error.
(a) As training on code continues, bad-style answers remain rare in the held-out coding answers (left axis) and in the IFEval and MMLU-Pro answers (right axis).
(b) IFEval accuracy against the IFEval style fraction: nothing to correlate, although IFEval accuracy still falls.
(c) MMLU-Pro accuracy against the MMLU-Pro style fraction: the style stays below 2\% and accuracy within 1.3 points of the base model.}
\label{fig:drift1p7b}
\end{figure*}

\Cref{sec:styledrift} showed Privileged-Context Style Drift for \sdpo\ on Qwen3-8B.
The same training on Qwen3-1.7B does not develop it, and the reason is instructive.

\paragraph{The 1.7B teacher does not review.}
Under the same privileged prompt (``Correct solution: ... Correctly solve the original question.'') the 1.7B teacher does not comment on the program it is shown.
It copies the program and writes nothing else: in the traces of the three 1.7B \method\ seeds, 0 of 5,018 teacher answers written with a correct solution in the prompt open as a review, and 10 show two of the four marks at all.
Reading the template as ``review this code'' requires a model that can reflect on an answer given in its context.
The 1.7B model treats the solution as text to reproduce.
Since the teacher never produces the reviewer's style, there is nothing for the student to copy.

\paragraph{The 1.7B student does not drift.}
\Cref{fig:drift1p7b} repeats the three panels of \cref{fig:sdpodrift} for the three 1.7B seeds.
Unwanted teacher-style answers stay below 1\% of the held-out coding answers at every step and below 0.5\% of the IFEval answers (base model 0.2\%).
IFEval nonetheless falls by 4.8 points (67.8 for the base model, 63.0 at step 400), so the forgetting of the 1.7B \sdpo\ student has a cause other than the style, and the GefenMuon-trained 1.7B runs of \cref{app:ablations} keep IFEval within one point of the base model.
The 1.7B student learns the task itself as well as the 8B student does: \lcb\ rises from 15.1 for the base model to about 35 at step 400.

The drift is therefore not a property of the model's weakness but of the \textbf{privileged prompt met by a model capable} of acting on it.
It is unlikely to disappear with stronger models.

%% file: sections/appendix_benchmarks.tex
\section{Benchmarks and Baselines}
\label{app:benchmarks}

\paragraph{\lcb.}
\lcb\ holds competitive-programming questions with hidden test suites.
We take the 131 questions released between February and May 2025, as the \sdpo\ paper does.
The same questions serve for training and for validation, with different verifiers: training scores a program on the public tests (a random half of each suite, drawn once for all runs), validation on the full suite.
A validation run samples four programs per question at temperature 0.6 and reports the pass rate averaged over the 524 samples (avg@4), the ``\lcb\ accuracy'' of every table and figure.
With 524 Bernoulli trials one validation value has a standard error of about 2 points.

\paragraph{\ifeval.}
\ifeval\ holds 541 prompts with \textbf{verifiable formatting constraints} (word counts, letter case, required phrases, sections, JSON output).
We report the prompt-level strict accuracy, the fraction of prompts whose answer meets every constraint, with greedy decoding, the chat template and thinking off (as in training), through lm-eval with vLLM.

\paragraph{\mmlupro.}
\mmlupro\ holds 12,032 multiple-choice questions with ten options over 14 subjects (mathematics, physics, chemistry, law, engineering, health and others).
The harness prompts with five chain-of-thought examples as chat turns and scores the exact match of the final option letter, with the same decoding as \ifeval.

\paragraph{Remembering.}
The forgetting measure of \cref{tab:main} and \cref{fig:front} is the product of the \ifeval\ and \mmlupro\ accuracies of a checkpoint, each divided by the base model's value, in percent. 100 means no loss on either benchmark.

\paragraph{Baselines.}
\sdpo\ runs with AdamW at both model sizes, with the hyper-parameters of the original paper and the same seeds and data order as \method. The original paper trains this task for 80 to 120 steps (its Table 9 reports step 80, and its released configuration runs 120), while we extend the analysis to 400 training steps.
DRIFT (\cref{app:drift}) runs from its own code with the hyper-parameters of its paper, on four B300 GPUs for 400 steps, one seed.

%% file: sections/appendix_hyper.tex
\section{Hyper-Parameters}
\label{app:hyper}

\Cref{tab:hyper} lists every training and evaluation setting of the runs in this paper.

\paragraph{Implementation details.}
Every training step samples 256 teacher responses, $n_q$ per question: 8 for every question at the first step and the allocation of \cref{sec:ada} afterwards.
It then takes 32 optimizer updates of 8 consecutive responses each, in question order.
After the first update the student differs from the student at the start of the step, so each per-token term of the loss in \cref{eq:tr} is multiplied by the clipped ratio
\begin{equation}
\min\!\left(\frac{\pis(\hat y_\tau \mid x, \hat y_{<\tau})}{\pi_{\theta_{\text{old}}}(\hat y_\tau \mid x, \hat y_{<\tau})},\, 2\right)
\label{eq:isclip}
\end{equation}
where $\hat y$ is the teacher's response of \cref{eq:teacher-rollout}, $\pis$ the current student and $\pi_{\theta_{\text{old}}}$ the student at the start of the step, both under the plain prompt.
The ratio is inherited from the \sdpo\ implementation and is clipped at 2.
No ratio compares the student with the teacher: the loss fits the teacher's distribution along the teacher's own response, as \cref{eq:tr} states.
The teacher's generation and verification round is the extra cost of the method: a step takes 237 s against 113 s for \sdpo\ at 8B on four B300 GPUs, and 416 s against 253 s at 1.7B on one GPU, mean over three seeds (\cref{tab:hyper}).

\paragraph{Use of AI assistants.}
We used an AI assistant for coding, for running and monitoring the experiments, and for grammar checking.

\paragraph{Code release and licences.}
Our code is released as a patch on the \sdpo\ repository, a fork of verl \citep{sheng2024hybridflow}, whose Apache 2.0 licence, like that of verl and of the Qwen3 weights, permits the derivative release.
The patch and the modules it adds carry the same licence.
The benchmarks are used unchanged from their public releases (\cref{app:benchmarks}): LiveCodeBench is distributed under a Creative Commons licence, IFEval under Apache 2.0 and MMLU-Pro under MIT.

\begin{table*}[t]
\centering
\small
\begin{tabular}{@{}l p{0.56\textwidth}@{}}
\toprule
Setting & Value \\
\midrule
Models & Qwen3-8B and Qwen3-1.7B, thinking disabled in training and evaluation (as in \sdpo) \\
Questions & \lcb, February to May 2025, one fixed public/private test split for all runs (\cref{app:benchmarks}) \\
Prompt length / response length & 2048 / 8192 tokens \\
Questions per step $B$ / rollouts per question $n$ & 32 / 8 (256 per step) \\
Optimizer updates per step & 32, of 8 consecutive responses each \\
Learning rate / weight decay / gradient clip & $10^{-6}$ constant, no warm-up / 0.01 / 1.0 \\
AdamW betas & (0.9, 0.999) \\
EMA teacher rate $\rho$ & 0.01 \\
Divergence & reverse KL, top-$K = 20$ plus tail bucket, within-step importance ratio clipped at 2 (\cref{eq:isclip}) \\%
Sampling (train) / (validation) & temperature 1.0 / temperature 0.6, top-$p$ 0.95, 4 samples per question. Every \lcb\ accuracy in this paper is the pass rate averaged over the 4 samples (avg@4) \\
Privileged prompt length & at most 10240 tokens \\
Training tests / validation tests & random half of the public tests / full suite \\
Steps & 400 per run, three data-order seeds, validation every 5 steps. Step 100 matches the training budget of the \sdpo\ paper and is a second point of comparison (\cref{tab:step100}).
\\
Base model (step 0) & \lcb\ / \ifeval\ / \mmlupro: Qwen3-8B 27.3 / 81.5 / 63.3, Qwen3-1.7B 15.1 / 67.8 / 46.0 \\
Step time & mean over three seeds. 8B on four B300 GPUs: \sdpo\ 113 s, \method\ 237 s (one more generation and verification round per step). 1.7B on one GPU: \sdpo\ 253 s, \method\ 416 s \\
Run time & 400 steps with validations, mean over the uninterrupted seeds. 8B: \sdpo\ 18 h, \method\ 32 h. 1.7B: \sdpo\ 36 h, \method\ 58 h \\
\midrule
Teacher rollouts: decoding & same as the student rollouts, verified with the training tests \\
Teacher rollouts: replacement & failed teacher sample replaced by a uniform passing sibling (\cref{eq:replacement}) \\
Success memory & distinct passing texts per question, student entries preferred, persisted with the checkpoint \\
Adaptive allocation & $n_q \propto \hat p_q^{-1/2}$, bounds $[3, 16]$, $\varepsilon = 16^{-2}$, unseen questions 8, weights of mean one \\
Teacher reset: period $K$ & 100 steps \\
Optimizer & GefenMuon, momentum 0.95, Nesterov, 5 Newton-Schulz steps, 8-bit momentum, RMS matched to AdamW (\cref{eq:muon}). AdamW for embeddings, output head and norms \\
\midrule
Baselines & \sdpo\ with AdamW at both sizes, as in the original paper (\cref{app:benchmarks}) \\
\midrule
Hardware & four B300 GPUs per 8B run, one per 1.7B run.
Fully sharded data parallel training (FSDP2 for GefenMuon runs, FSDP for AdamW runs), vLLM for rollouts \\
Held-out evaluation & \ifeval\ and \mmlupro\ (\cref{app:benchmarks}) via lm-eval with vLLM, at steps 100, 200, 300, 400. Every \ifeval\ number in this paper is the prompt-level strict accuracy \\
\bottomrule
\end{tabular}
\caption{\textbf{Training and evaluation settings}.
Shared values are those of \sdpo\ for \lcb\ (their Table 12).
The component settings are ours.
Nothing was tuned per model size.}
\label{tab:hyper}
\end{table*}

%% file: refs.bib
@article{hubotter2026sdpo,
  title={Reinforcement learning via self-distillation},
  author={H{\"u}botter, Jonas and L{\"u}beck, Frederike and Behric, Lejs and Baumann, Anton and Bagatella, Marco and Marta, Daniel and Hakimi, Ido and Shenfeld, Idan and Buening, Thomas Kleine and Guestrin, Carlos and others},
  journal={arXiv preprint arXiv:2601.20802},
  year={2026}
}

@article{shao2024deepseekmath,
  title={Deepseekmath: Pushing the limits of mathematical reasoning in open language models},
  author={Shao, Zhihong and Wang, Peiyi and Zhu, Qihao and Xu, Runxin and Song, Junxiao and Bi, Xiao and Zhang, Haowei and Zhang, Mingchuan and Li, YK and Wu, Yang and others},
  journal={arXiv preprint arXiv:2402.03300},
  year={2024}
}

@article{xiong2025reinforceada,
  doi={10.48550/arXiv.2510.04996},
  title={{Reinforce-Ada}: An Adaptive Sampling Framework under Non-linear {RL} Objectives},
  author={Xiong, Wei and Ye, Chenlu and Liao, Baohao and Dong, Hanze and Xu, Xinxing and Monz, Christof and Bian, Jiang and Jiang, Nan and Zhang, Tong},
  journal={arXiv preprint arXiv:2510.04996},
  year={2025},
}

@inproceedings{nguyen2026vip,
  title={Adaptive rollout allocation for online reinforcement learning with verifiable rewards},
  author={Nguyen, Trung Hieu and Nguyen, Bao and Ma, Wenao and Zhao, Yuzhi and She, Ruifeng and Nguyen, Viet Anh},
  booktitle={International Conference on Learning Representations},
  volume={2026},
  pages={136100--136132},
  year={2026}
}

@article{liu2025muon,
  title={Muon is scalable for llm training},
  author={Liu, Jingyuan and Su, Jianlin and Yao, Xingcheng and Jiang, Zhejun and Lai, Guokun and Du, Yulun and Qin, Yidao and Xu, Weixin and Lu, Enzhe and Yan, Junjie and others},
  journal={arXiv preprint arXiv:2502.16982},
  year={2025}
}

@misc{jordan2024muon,
  url={https://kellerjordan.github.io/posts/muon/},
  title={{Muon}: An optimizer for hidden layers in neural networks},
  author={Jordan, Keller and Jin, Yuchen and Boza, Vlado and You, Jiacheng and Cesista, Franz and Newhouse, Laker and Bernstein, Jeremy},
  year={2024},
  howpublished={\url{https://kellerjordan.github.io/posts/muon/}}
}

@article{benedek2026gefen,
  title={Gefen: Optimized Stochastic Optimizer},
  author={Benedek, Nadav and Koren, Tomer and Fried, Ohad},
  journal={arXiv preprint arXiv:2606.13894},
  year={2026}
}

@inproceedings{agarwal2024gkd,
  doi={10.48550/arXiv.2306.13649},
  title={On-Policy Distillation of Language Models: Learning from Self-Generated Mistakes},
  author={Agarwal, Rishabh and Vieillard, Nino and Zhou, Yongchao and Stanczyk, Piotr and Ramos, Sabela and Geist, Matthieu and Bachem, Olivier},
  booktitle={International Conference on Learning Representations (ICLR)},
  year={2024}
}

@article{gu2024minillm,
  title={Minillm: On-policy distillation of large language models},
  author={Gu, Yuxian and Dong, Li and Wei, Furu and Huang, Minlie},
  journal={arXiv preprint arXiv:2306.08543},
  year={2023}
}

@article{hinton2015distilling,
  doi={10.48550/arXiv.1503.02531},
  title={Distilling the Knowledge in a Neural Network},
  author={Hinton, Geoffrey and Vinyals, Oriol and Dean, Jeff},
  journal={arXiv preprint arXiv:1503.02531},
  year={2015}
}

@article{vapnik2009privileged,
  doi={10.1016/j.neunet.2009.06.042},
  title={A new learning paradigm: Learning using privileged information},
  author={Vapnik, Vladimir and Vashist, Akshay},
  journal={Neural Networks},
  volume={22},
  number={5-6},
  pages={544--557},
  year={2009}
}

@article{lopezpaz2016unifying,
  title={Unifying distillation and privileged information},
  author={Lopez-Paz, David and Bottou, L{\'e}on and Sch{\"o}lkopf, Bernhard and Vapnik, Vladimir},
  journal={arXiv preprint arXiv:1511.03643},
  year={2015}
}

@article{kirkpatrick2017overcoming,
  title={Overcoming catastrophic forgetting in neural networks},
  author={Kirkpatrick, James and Pascanu, Razvan and Rabinowitz, Neil and Veness, Joel and Desjardins, Guillaume and Rusu, Andrei A and Milan, Kieran and Quan, John and Ramalho, Tiago and Grabska-Barwinska, Agnieszka and others},
  journal={Proceedings of the national academy of sciences},
  volume={114},
  number={13},
  pages={3521--3526},
  year={2017},
  publisher={National Academy of Sciences}
}

@inproceedings{jain2024livecodebench,
  title={Livecodebench: Holistic and contamination free evaluation of large language models for code},
  author={Jain, Naman and Gu, Alex and Li, Wen-Ding and Yan, Fanjia and Zhang, Tianjun and Wang, Sida and Solar-Lezama, Armando and Sen, Koushik and Stoica, Ion},
  booktitle={International Conference on Learning Representations},
  volume={2025},
  pages={58791--58831},
  year={2025}
}

@article{zhou2023ifeval,
  title={Instruction-following evaluation for large language models},
  author={Zhou, Jeffrey and Lu, Tianjian and Mishra, Swaroop and Brahma, Siddhartha and Basu, Sujoy and Luan, Yi and Zhou, Denny and Hou, Le},
  journal={arXiv preprint arXiv:2311.07911},
  year={2023}
}

@article{wang2024mmlupro,
  title={Mmlu-pro: A more robust and challenging multi-task language understanding benchmark},
  author={Wang, Yubo and Ma, Xueguang and Zhang, Ge and Ni, Yuansheng and Chandra, Abhranil and Guo, Shiguang and Ren, Weiming and Arulraj, Aaran and He, Xuan and Jiang, Ziyan and others},
  journal={Advances in Neural Information Processing Systems},
  volume={37},
  pages={95266--95290},
  year={2024}
}

@article{yang2025qwen3,
  title={Qwen3 technical report},
  author={Yang, An and Li, Anfeng and Yang, Baosong and Zhang, Beichen and Hui, Binyuan and Zheng, Bo and Yu, Bowen and Gao, Chang and Huang, Chengen and Lv, Chenxu and others},
  journal={arXiv preprint arXiv:2505.09388},
  year={2025}
}

@article{polyak1992acceleration,
  title={Acceleration of stochastic approximation by averaging},
  author={Polyak, Boris T and Juditsky, Anatoli B},
  journal={SIAM journal on control and optimization},
  volume={30},
  number={4},
  pages={838--855},
  year={1992},
  publisher={SIAM}
}

@article{lin1992selfimproving,
  doi={10.1007/BF00992699},
  title={Self-improving reactive agents based on reinforcement learning, planning and teaching},
  author={Lin, Long-Ji},
  journal={Machine Learning},
  volume={8},
  pages={293--321},
  year={1992}
}

@article{zelikman2022star,
  doi={10.48550/arXiv.2203.14465},
  title={{STaR}: Bootstrapping Reasoning With Reasoning},
  author={Zelikman, Eric and Wu, Yuhuai and Mu, Jesse and Goodman, Noah D.},
  journal={Advances in Neural Information Processing Systems},
  year={2022}
}

@article{yuan2023rft,
  doi={10.48550/arXiv.2308.01825},
  title={Scaling Relationship on Learning Mathematical Reasoning with Large Language Models},
  author={Yuan, Zheng and Yuan, Hongyi and Li, Chengpeng and Dong, Guanting and Lu, Keming and Tan, Chuanqi and Zhou, Chang and Zhou, Jingren},
  journal={arXiv preprint arXiv:2308.01825},
  year={2023}
}

@inproceedings{shinn2023reflexion,
  doi={10.52202/075280-0377},
  title={{Reflexion}: Language Agents with Verbal Reinforcement Learning},
  author={Shinn, Noah and Cassano, Federico and Gopinath, Ashwin and Narasimhan, Karthik and Yao, Shunyu},
  booktitle={Advances in Neural Information Processing Systems},
  volume={36},
  pages={8634--8652},
  year={2023}
}

@article{luo2026drift,
  doi={10.48550/arXiv.2606.30345},
  title={{DRIFT}: Difficulty Routing Self-Distillation with Rhythm-Gated Exploration and Success Buffer Training},
  author={Luo, Haisen and Liu, Yiwei and Wang, Haoning and Liu, Dan and Yin, Junxi and Wang, Haotian and Zhang, Lei and Tian, Xiaoyu and Chen, Shuaiting and Song, Yuansheng and Guo, Baoyan and Yan, Xiongfei and Yang, Bolan and Liu, Chengwei and Cui, Ming and Chen, Jiong},
  journal={arXiv preprint arXiv:2606.30345},
  year={2026}
}

@article{guo2025deepseekr1,
  title={DeepSeek-R1 incentivizes reasoning in LLMs through reinforcement learning},
  author={Guo, Daya and Yang, Dejian and Zhang, Haowei and Song, Junxiao and Wang, Peiyi and Zhu, Qihao and Xu, Runxin and Zhang, Ruoyu and Ma, Shirong and Bi, Xiao and others},
  journal={Nature},
  volume={645},
  number={8081},
  pages={633--638},
  year={2025},
  publisher={Nature Publishing Group UK London}
}

@article{li2026srpo,
  doi={10.48550/arXiv.2604.02288},
  title={Unifying Group-Relative and Self-Distillation Policy Optimization via Sample Routing},
  author={Li, Gengsheng and Yang, Tianyu and Fang, Junfeng and Song, Mingyang and Zheng, Mao and Guo, Haiyun and Zhang, Dan and Wang, Jinqiao and Chua, Tat-Seng},
  journal={arXiv preprint arXiv:2604.02288},
  year={2026}
}

@article{agrawal2026distil,
  doi={10.48550/arXiv.2606.05152},
  title={Reinforcement Learning from Rich Feedback with Distributional {DAgger}},
  author={Agrawal, Rishabh and Fein-Ashley, Jacob and Rashidinejad, Paria},
  journal={arXiv preprint arXiv:2606.05152},
  year={2026}
}

@article{liu2026scsdpo,
  doi={10.48550/arXiv.2605.27765},
  title={Restoring the Sweet Spot: Pass-Rate Weighted Self-Distillation for {LLM} Reasoning},
  author={Liu, Zehao and Cao, Yuanpu and Chen, Jinghui and Honavar, Vasant G.},
  journal={arXiv preprint arXiv:2605.27765},
  year={2026}
}

@article{wang2026pgpo,
  doi={10.48550/arXiv.2606.03620},
  title={Physics-Guided Policy Optimization with Self-Distillation},
  author={Wang, Ke and Wu, Yuning and Liu, Haoran and Jia, Chaoqun and Chen, Devin and Wei, Kai},
  journal={arXiv preprint arXiv:2606.03620},
  year={2026}
}

@article{sheng2024hybridflow,
  doi={10.48550/arXiv.2409.19256},
  title={{HybridFlow}: A Flexible and Efficient {RLHF} Framework},
  author={Sheng, Guangming and Zhang, Chi and Ye, Zilingfeng and Wu, Xibin and Zhang, Wang and Zhang, Ru and Peng, Yanghua and Lin, Haibin and Wu, Chuan},
  journal={arXiv preprint arXiv:2409.19256},
  year={2024}
}
